\documentclass[10pt,journal,letterpaper]{IEEEtran}

\usepackage{iftex}

\ifXeTeX

  \usepackage[T1]{fontenc}

\fi

\usepackage[letterpaper,margin=1in,includehead,headheight=12pt,headsep=8pt]{geometry}

\usepackage{amsmath,amssymb,graphicx,booktabs,multirow,makecell,cite,stfloats}

\usepackage[table]{xcolor}

\usepackage{overpic,capt-of,eso-pic}

\usepackage{microtype}

\usepackage{xurl}

\usepackage[hidelinks]{hyperref}

\DeclareMathOperator*{\argmin}{arg\,min}

\newcommand{\method}{DriveZip}

\begin{document}

\bstctlcite{ieee:control}

\title{DriveZip: Geometry- and Semantics-Guided Visual Token Compression for Driving Vision-Language-Action Models}

\author{%
  Lin Sha\textsuperscript{1},
  Qinghai Miao\textsuperscript{1,*},
  Min Huang\textsuperscript{1},
  Wei Ji\textsuperscript{2},
  Chaoyang Zhao\textsuperscript{3},
  Haiyun Guo\textsuperscript{3,*}, and
  Jinqiao Wang\textsuperscript{3}\\[0.4em]
  {\small \textsuperscript{1}School of Artificial Intelligence, University of Chinese Academy of Sciences, Beijing 100049, China}\\
  {\small \textsuperscript{2}School of Intelligence Science and Technology, Nanjing University, Suzhou 215163, China}\\
  {\small \textsuperscript{3}Foundation Model Research Center, Institute of Automation, Chinese Academy of Sciences, Beijing 100190, China}\\[0.35em]
  {\small \textsuperscript{*}Corresponding authors}%
}

\AddToShipoutPictureFG*{%
  \AtPageLowerLeft{%
    \raisebox{0.45in}{\hspace*{1in}\parbox[b]{6.5in}{\footnotesize
      This work has been submitted to the IEEE for possible publication. Copyright may be transferred without notice, after which this version may no longer be accessible.}}}}
\IEEEaftertitletext{\vspace{-24pt}}
\maketitle

\begin{abstract}
High-resolution images and multi-view, multi-frame observations impose substantial inference costs on vision-language-action models for autonomous driving. Reducing these costs through visual token compression requires preserving planning-relevant information about traffic participants and drivable space, which involves two coupled decisions: how to select representative tokens and how to assign and aggregate source patches around them. To address this challenge, we introduce DriveZip, a geometry- and semantics-guided compression framework that operates within the vision transformer to reduce computation in subsequent visual blocks and the language model. For representative selection, DriveZip combines predicted actor and road support with visual diversity to prioritize driving-relevant regions while maintaining visual coverage. To construct informative representations around the selected tokens, it complements image-plane proximity with predicted relative depth for patch grouping and learns aggregation weights under the trajectory planning objective. At 10\% post-compression token retention, DriveZip achieves the lowest average collision rates among the evaluated compression methods on both nuScenes planners. On NAVSIM, it achieves a Predictive Driver Model Score of 87.55, exceeding the strongest compression baseline by 3.28 points and retaining 95.2\% of the uncompressed planner’s score. On the evaluated NeuroNCAP rollouts, DriveZip obtains mean and macro scores of 2.22 and 2.07, compared with 2.14 and 2.02 for the uncompressed planner. Alongside these planning results, DriveZip delivers end-to-end speedups of 1.32–1.64× across four inference configurations, including 1.40× under SGLang compared with 1.18× for the fastest compression baseline.
\end{abstract}


\section{Introduction}

Advances in vision-language models (VLMs) have improved scene understanding and multimodal reasoning~\cite{bai2025qwen25vl}, with applications to complex driving scenarios~\cite{wang2026rac3}. Building on these capabilities, vision-language-action (VLA) models leverage rich visual observations for autonomous driving~\cite{chi2025impromptu,wang2025omnidrive,zhou2026qwendrive}. High-resolution images capture fine details, while multi-view input and historical frames extend spatial and temporal coverage~\cite{han2026applevlm}. However, the resulting visual sequences impose substantial costs on the vision encoder and language model. Visual token compression must reduce these costs while preserving planning-relevant information about traffic participants and drivable space.

\begin{figure*}[t]
\centering
\includegraphics[width=\textwidth]{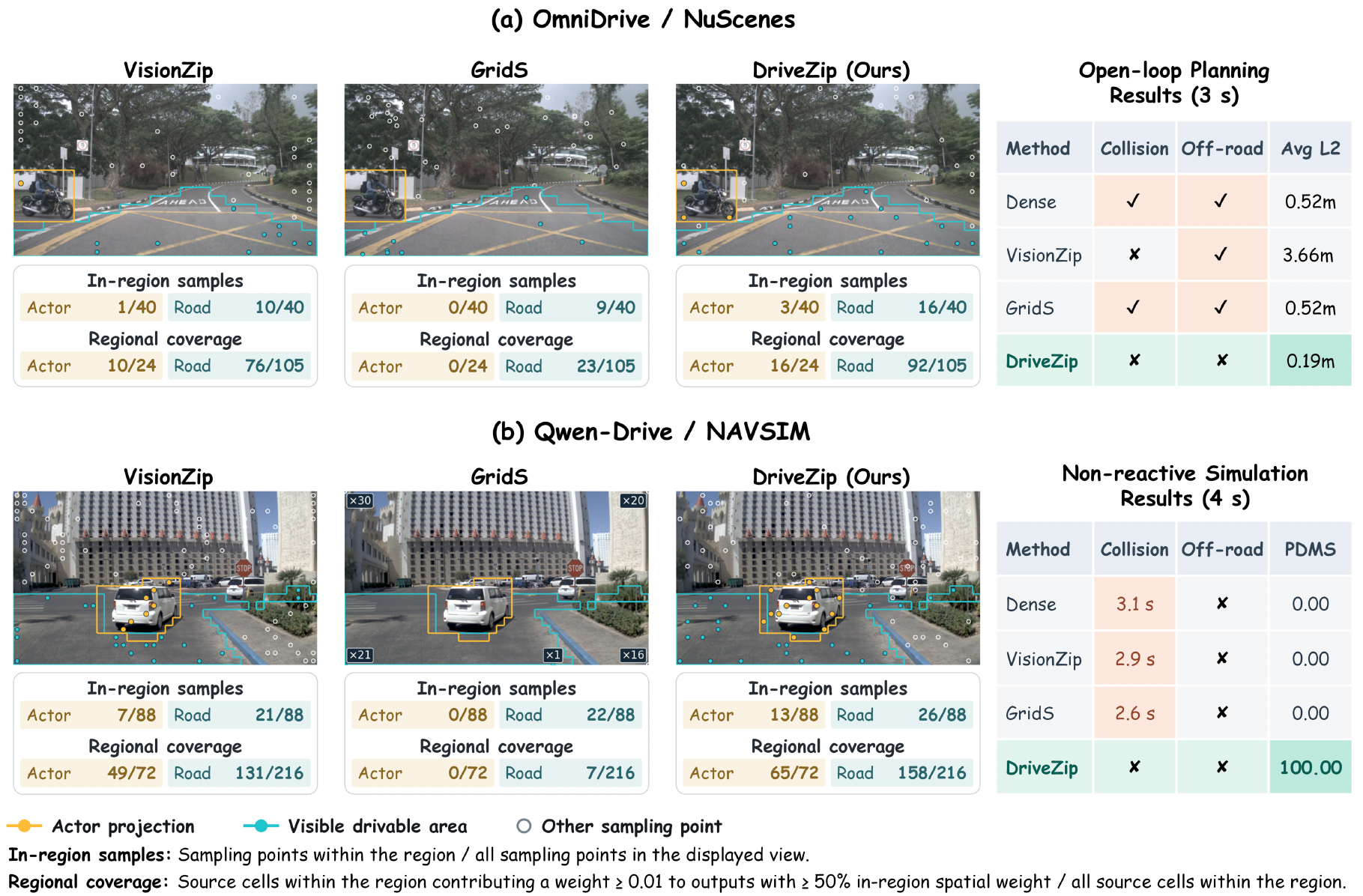}
\caption{Comparison of representative sampling, regional coverage, and planning outcomes at 10\% post-compression token retention. Visualizations show the current front view, while planning uses the full input of each host. GridS labels indicate the number of queries mapped to the same cell. All source cells participate in \method{}'s aggregation, regardless of whether they satisfy the regional coverage criterion. Check and cross marks indicate event occurrence and absence, respectively. Panel (b) reports the time to collision within the four-second non-reactive simulation.}
\label{fig:motivation}
\par\vspace{18pt}
\end{figure*}

Existing visual token compression methods employ attention-based pruning, diversity-based selection, or similarity-based merging~\cite{chen2024fastv,alvar2025divprune,yang2025visionzip}. Task-aware approaches further exploit action prediction or foreground reconstruction to guide token selection and feature sampling~\cite{feng2026grids,yu2026ac2vla,cao2026fastdrivevla}. However, both paradigms can suffer planning degradation. As illustrated in Fig.~\ref{fig:motivation}, the training-free VisionZip incurs a considerably larger displacement error than uncompressed OmniDrive-L, whereas the learned GridS concentrates queries at a few peripheral locations, samples no points within the leading vehicle's region, and predicts a colliding trajectory in the Qwen-Drive example. To formulate driving-oriented compression, we distinguish two coupled decisions: where to allocate representative tokens and how to construct their aggregated features. Representative selection determines the locations around which source features are summarized, while assignment and aggregation determine what information each representative ultimately retains. Allocating more samples to driving-relevant regions alone may be insufficient. In Fig.~\ref{fig:motivation}(b), GridS and VisionZip have similar numbers of road-region samples, yet the concentrated sampling of GridS is accompanied by substantially lower regional coverage. In-region sample counts therefore do not necessarily reflect source-cell coverage during aggregation. Moreover, regional coverage alone does not fully characterize the planning utility of compressed representations. In Fig.~\ref{fig:motivation}(a), VisionZip achieves greater road-region coverage than GridS yet incurs a substantially larger displacement error. These observations motivate the joint design of representative selection, patch assignment, and feature aggregation for driving-oriented compression.

To address these challenges, we introduce \method{}, a geometry- and semantics-guided visual token compression framework for driving VLA models. For representative selection, \method{} combines predicted actor and road support with visual diversity to prioritize driving-relevant regions while maintaining visual coverage. Since nearby image patches may correspond to scene elements at different depths, \method{} complements image-plane proximity with predicted relative depth for geometry-aware patch assignment. Within each group, it learns semantics-aware aggregation weights under the trajectory planning objective to account for the planning relevance of individual source patches. Semantic and depth predictions are obtained directly from intermediate visual features, requiring neither auxiliary annotations nor a depth teacher at inference. By performing compression within the vision transformer (ViT), \method{} shortens the visual sequence processed by subsequent visual blocks and the language model, reducing computation in both components. Our main contributions are threefold:
\begin{itemize}
    \item We introduce a driving-oriented representative selection mechanism that prioritizes traffic participants and drivable regions while maintaining visual diversity under a fixed token budget.
    \item We develop a geometry-aware patch assignment and feature aggregation mechanism that integrates image-plane proximity with relative depth and learns semantics-aware aggregation weights under the trajectory planning objective.
    \item We evaluate \method{} on three driving VLA models across open-loop planning, non-reactive simulation~\cite{dauner2024navsim}, and reactive closed-loop driving~\cite{ljungbergh2024neuroncap}, demonstrating favorable planning--efficiency trade-offs at 10\% post-compression token retention and the lowest end-to-end latency across all four evaluated inference configurations.
\end{itemize}

\section{Related Work}
\label{sec:related}
\begin{figure*}[t]
\centering
\includegraphics[width=.87\textwidth]{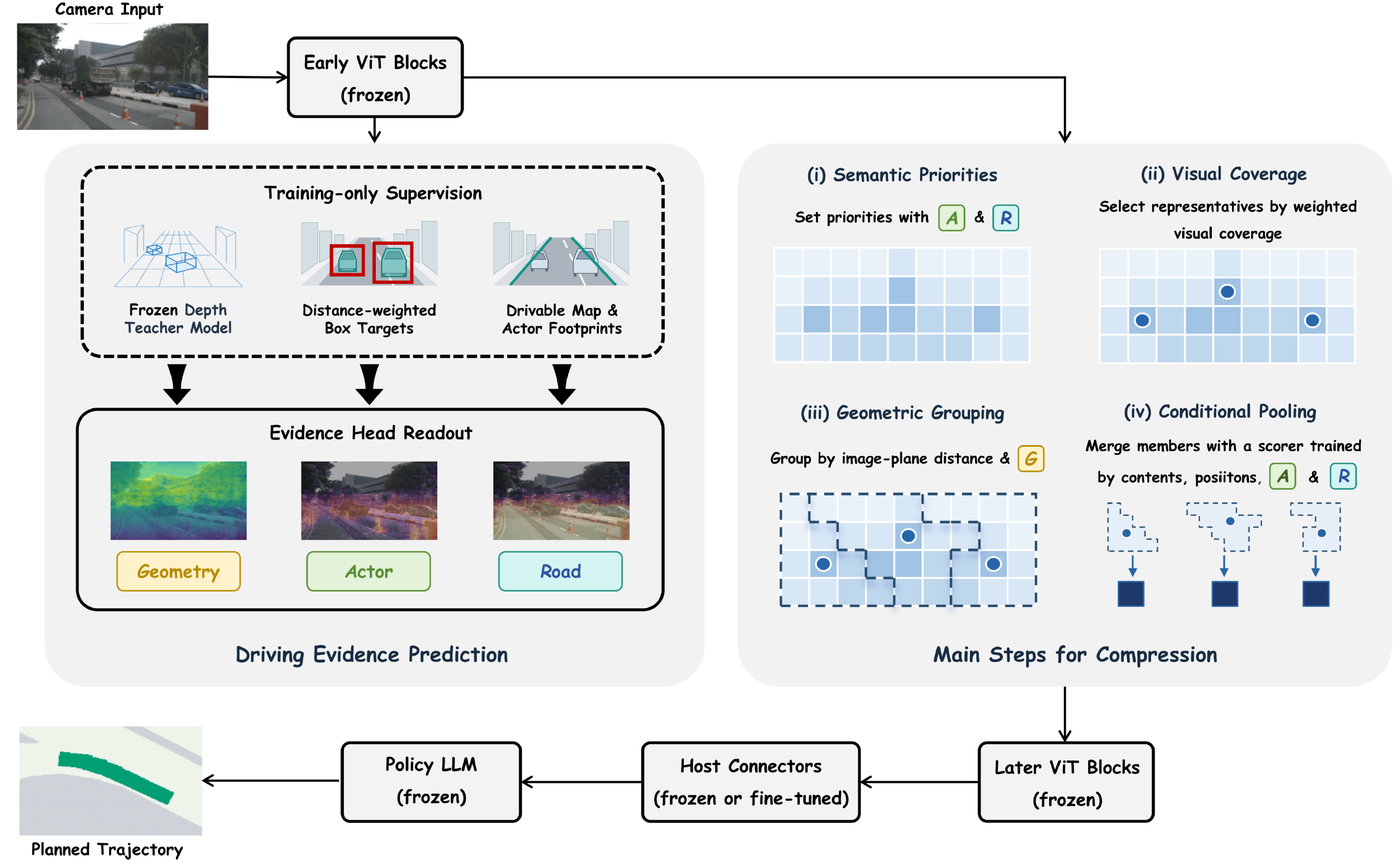}
\caption{Overview of \method{}. Stage 1 trains three evidence heads on frozen ViT features using actor annotations, drivable-area maps, and a depth teacher. Stage 2 freezes these heads and trains the content encoder and shared scorer under the planning objective. At inference, semantic evidence guides representative selection (i--ii), relative depth complements spatial assignment (iii), and learned weights aggregate grouped features (iv). Compact units then pass through the remaining ViT blocks and host connector.}
\label{fig:framework}
\end{figure*}

\subsection{Visual token compression and driving-specific pruning}
Training-free compression uses attention, similarity, or proxy gradients~\cite{chen2024fastv,alvar2025divprune,yang2025visionzip,wang2026informationhorizon,endo2025feather,zhang2026trio}, while downstream supervision guides learned selectors and resamplers~\cite{zhu2025visionselector,feng2026grids,yu2026ac2vla,mao2025prune,shi2026skipris}. Driving VLMs exploit redundancy across views and frames for question answering~\cite{xiong2026prune2drive,yang2026mvpruner,sha2026stprune}. For planning, FastDriveVLA uses foreground reconstruction and VLDrive combines reconstruction with temporal aggregation~\cite{cao2026fastdrivevla,zhang2025vldrive}. LaTP uses LiDAR range and image content for token selection~\cite{lu2025latp}. Depth also helps determine which patches can share a representative. Since adjacent patches may lie on different surfaces, \method{} groups them by image-plane distance and predicted relative depth.

\subsection{Driving planners and spatial supervision}
Driving VLAs plan from single images, surround views, or camera histories~\cite{chi2025impromptu,wang2025omnidrive,zhou2026qwendrive}. Their visual features can be supervised through cross-view geometry, perception distillation, or semantic targets~\cite{wang2026vggdrive,yang2026driveteach,li2026condensedrive}. SpaceDrive jointly encodes 3D positions from camera depth and ego history~\cite{li2026spacedrive}. SafeDrive evaluates candidate trajectories using traffic agents and road entities~\cite{kim2026safedrive}. To preserve these elements during compression, \method{} uses patch-level actor and road support both to select representatives and to weight each patch's contribution during pooling.

\section{Methodology}
\label{sec:method}

\subsection{Method Overview}
\label{sec:method-overview}

For each camera and timestamp, the early ViT blocks encode image $v$ into $N_v$ source units. Each unit is denoted by $X_i^{(v)}\in\mathbb{R}^{P\times d}$, containing $P$ feature positions of dimension $d$. Given a retention ratio $r$, the objective is to compress these units into $K_v=\lfloor rN_v\rfloor$ compact units, with $1\leq K_v\leq N_v$, while preserving planning-relevant information. We omit the image index $v$ hereafter for brevity.

As illustrated in Fig.~\ref{fig:framework}, \method{} predicts semantic and geometric evidence from intermediate ViT features to guide representative selection, patch assignment, and feature aggregation. Actor and road support prioritize driving-relevant regions during selection, relative depth complements image-plane proximity during assignment, and planning-supervised weights determine the contributions of grouped features. The compact units preserve the feature shape and representative positions required by the subsequent visual blocks and host connector.

\subsection{Semantic and Geometric Evidence}

Three heads with disjoint parameters are trained on frozen visual features to predict actor support ($A$), drivable-area support ($R$), and relative log-depth ($G$):
\begin{equation}
a_i=\sigma(h_A(X_i)),\quad
r_i=\sigma(h_R(X_i)),\quad
g_i=h_G(X_i).
\end{equation}

\subsubsection{Actor and Road Supervision}
Actor Support prioritizes nearby traffic participants. Let $s_{io}$ denote the projected box coverage of unit $i$ by actor $o$, $d_o$ its horizontal distance from the ego vehicle, and $d_0$ the median training-set actor distance:
\begin{subequations}
\begin{equation}
a_i^*=\max_o\frac{s_{io}}{1+d_o/d_0}.
\end{equation}

Road Support uses a projected drivable-map prior $m_i$, averaged over four samples per unit, including locations inside actor boxes. Footprint supervision additionally accounts for drivable ground beneath actors:
\begin{equation}
\label{eq:road-target}
r_i^*=(1-b_i)m_i+\max_o(s_{io}\omega_o),
\end{equation}
\end{subequations}
where $b_i=\max_o s_{io}$ and $\omega_o$ is the drivable fraction of actor $o$'s footprint. If no box overlaps unit $i$, then $a_i^*=0$ and $r_i^*=m_i$. Dataset-specific supervision and sampling details are provided in the supplement.

Both semantic heads use balanced binary cross-entropy. Given predictions $p$ and soft targets $y$, let $P_y=\{i:y_i>0\}$, $Z_y=\{i:y_i=0\}$, and $\ell_i=-y_i\log p_i-(1-y_i)\log(1-p_i)$.
\begin{equation}
\begin{aligned}
\mathcal B(p,y)
&=\frac{1}{2}\left[
\frac{\sum_{i\in P_y}\ell_i}{|P_y|}
+\frac{\sum_{i\in Z_y}\ell_i}{|Z_y|}
\right],\\
\mathcal L_{\mathrm{sem}}
&=\mathcal B(a,a^*)+\mathcal B(r,r^*).
\end{aligned}
\end{equation}
If either set is empty, only the nonempty set is averaged.

\subsubsection{Geometry Supervision}
To support depth-aware grouping, we supervise relative depth and local depth differences using standardized log-depth targets $g_i^*$ from a frozen depth teacher:
\begin{equation}
\begin{aligned}
\mathcal L_G^{\mathrm{depth}}
&=\sum_i w_i H(g_i,g_i^*),\\
\mathcal L_G^{\mathrm{edge}}
&=\sum_{(i,j)\in\mathcal E}w_{ij}H(g_i-g_j,g_i^*-g_j^*).
\end{aligned}
\end{equation}
Here $H$ is the Huber loss and $\mathcal E$ contains horizontal and vertical neighboring pairs. Each pair uses the lower of its two endpoint confidences. The normalization factors for the pointwise and pairwise terms are specified in the supplement. The geometry loss is $\mathcal L_G=\mathcal L_G^{\mathrm{depth}}+\mathcal L_G^{\mathrm{edge}}$. Neither the depth teacher nor auxiliary annotations are required at inference.
\subsection{Semantics- and Geometry-Guided Compression}
\label{sec:coverage}

\subsubsection{Representative Selection}

To balance driving relevance and visual diversity, we define the selection priority of unit $i$ as
\begin{equation}
\label{eq:selection-priority}
\rho_i=1+\lambda(a_i+r_i),
\end{equation}
where $\lambda$ controls semantic guidance. Let $D^{\mathrm{vis}}_{ij}$ denote the cosine distance between attention-key descriptors of units $i$ and $j$. We initialize selection with a priority-weighted medoid and subsequently perform priority-weighted farthest-point selection:
\begin{equation}
\label{eq:coverage}
\begin{aligned}
c_1&=\argmin_i\sum_j\rho_j D^{\mathrm{vis}}_{ij},\\
c_t&=\operatorname*{arg\,max}_{i\notin\mathcal S_{t-1}}
\rho_i\min_{c\in\mathcal S_{t-1}}D^{\mathrm{vis}}_{ic}.
\end{aligned}
\end{equation}
Here $\mathcal S_{t-1}$ contains the previously selected representatives. Selection terminates at $|\mathcal S_K|=K$. For key dimension $d_k$, distance matrix construction requires $O(N^2d_k)$ computation and $O(N^2)$ storage. Medoid initialization costs $O(N^2)$, followed by $O(NK)$ for greedy updates and patch assignment.

\begin{table*}[t]
\centering
\caption{Open-loop planning on single-view ImpromptuVLA and six-view OmniDrive-L at requested 25\% and 10\% retention.}
\label{tab:open-all}
\fontsize{8}{9.5}\selectfont
\renewcommand{\arraystretch}{1.15}
\setlength{\tabcolsep}{2.2pt}
\resizebox{\textwidth}{!}{%
\begin{tabular}{l|rrrrr|rrrrr|rrrrr}
\toprule
\multirow{2}{*}{Method}& \multicolumn{5}{c}{L2 (cm) $\downarrow$}
& \multicolumn{5}{c}{Collision (\%) $\downarrow$}
& \multicolumn{5}{c}{Intersection (\%) $\downarrow$} \\
\cmidrule(lr){2-6}\cmidrule(lr){7-11}\cmidrule(lr){12-16}
 & 1\,s & 2\,s & 3\,s & Avg. & Rel. $\uparrow$
& 1\,s & 2\,s & 3\,s & Avg. & Rel. $\uparrow$
& 1\,s & 2\,s & 3\,s & Avg. & Rel. $\uparrow$ \\
\midrule
\rowcolor{black!8}
\multicolumn{16}{c}{\itshape ImpromptuVLA --- single front view; input 1596$\times$1596; dense interface: 3,249 tokens} \\
Dense
& 13.89 & 28.31 & 53.40 & 31.87 & 100.00\%
& 0.00 & 0.08 & 0.70 & 0.26 & 100.00\%
& 0.27 & 1.26 & 4.00 & 1.84 & 100.00\% \\
\rowcolor{black!4}
\multicolumn{16}{c}{\itshape 25\% requested retention; DriveZip: 812/3,249 = 24.99\%} \\
+ VisionZip
& \textbf{13.82} & \textbf{28.17} & \textbf{53.17} & \textbf{31.72} & \textbf{100.47}\%
& 0.00 & 0.05 & 0.71 & 0.25 & 102.17\%
& 0.27 & 1.26 & 4.37 & 1.97 & 93.80\% \\
+ Information Horizon
& 13.98 & 28.45 & 53.29 & 31.91 & 99.88\%
& 0.00 & 0.05 & 0.68 & 0.24 & 106.82\%
& 0.25 & 1.33 & 4.47 & 2.02 & 91.48\% \\
+ GridS
& 14.05 & 30.05 & 57.69 & 33.93 & 93.92\%
& 0.00 & 0.05 & 0.96 & 0.34 & 77.05\%
& 0.27 & 1.66 & 5.63 & 2.52 & 73.19\% \\
+ VisionSelector
& 14.03 & 28.72 & 53.92 & 32.22 & 98.90\%
& 0.00 & 0.12 & 0.93 & 0.35 & 74.60\%
& 0.28 & 1.74 & 5.02 & 2.35 & 78.54\% \\
+ \textbf{DriveZip (ours)}
& 13.91 & 28.28 & 53.43 & 31.87 & 99.98\%
& \textbf{0.00} & \textbf{0.05} & \textbf{0.65} & \textbf{0.23} & \textbf{111.90}\%
& \textbf{0.23} & \textbf{1.21} & \textbf{4.10} & \textbf{1.85} & \textbf{99.70}\% \\
\rowcolor{black!4}
\multicolumn{16}{c}{\itshape 10\% requested retention; DriveZip: 324/3,249 = 9.97\%} \\
+ VisionZip
& 13.86 & \textbf{28.23} & \textbf{53.13} & \textbf{31.74} & \textbf{100.41}\%
& 0.00 & 0.07 & 0.78 & 0.28 & 92.16\%
& 0.27 & 1.35 & \textbf{4.52} & 2.04 & 90.24\% \\
+ Information Horizon
& 13.99 & 28.47 & 53.41 & 31.96 & 99.73\%
& 0.00 & 0.07 & 0.88 & 0.32 & 82.46\%
& 0.28 & 1.61 & 4.69 & 2.19 & 84.09\% \\
+ GridS
& \textbf{13.58} & 29.05 & 56.27 & 32.97 & 96.67\%
& 0.00 & 0.07 & 0.86 & 0.31 & 83.93\%
& 0.27 & 1.40 & 4.93 & 2.20 & 83.88\% \\
+ VisionSelector
& 14.07 & 28.95 & 54.58 & 32.53 & 97.95\%
& 0.00 & 0.08 & 1.03 & 0.37 & 70.15\%
& 0.30 & 1.83 & 6.13 & 2.75 & 67.00\% \\
+ \textbf{DriveZip (ours)}
& 14.00 & 28.58 & 53.98 & 32.19 & 99.01\%
& \textbf{0.00} & \textbf{0.03} & \textbf{0.63} & \textbf{0.22} & \textbf{117.50}\%
& \textbf{0.23} & \textbf{1.23} & 4.62 & \textbf{2.03} & \textbf{90.98}\% \\
\midrule
\rowcolor{black!8}
\multicolumn{16}{c}{\itshape OmniDrive-L --- six views; input 640$\times$640 per view; dense interface: 2,400 tokens} \\
Dense
& 26.03 & 49.84 & 83.20 & 53.03 & 100.00\%
& 0.58 & 0.73 & 1.64 & 0.99 & 100.00\%
& 0.78 & 2.24 & 5.40 & 2.81 & 100.00\% \\
+ fine-tuned projector
& 27.09 & 51.79	& 85.96 & 54.95 & 96.51\%
& 0.58 & 0.75 & 1.53 & 0.95 & 103.49\%
& 0.80 & 2.14 & 5.28 & 2.74 & 102.42\% \\
\rowcolor{black!4}
\multicolumn{16}{c}{\itshape 25\% requested retention; DriveZip: 600/2,400 = 25.00\%} \\
+ VisionZip
& 90.92 & 163.01 & 246.10 & 166.68 & 31.81\%
& 9.55 & 10.53 & 12.68 & 10.92 & 9.03\%
& 10.08 & 13.13 & 17.48 & 13.56 & 20.70\% \\
+ Information Horizon
& 363.08 & 603.70 & 845.95 & 604.24 & 8.78\%
& 80.76 & 81.36 & 82.07 & 81.40 & 1.21\%
& 81.13 & 81.91 & 82.72 & 81.92 & 3.43\% \\
+ GridS
& 28.46 & 54.55 & 90.67 & 57.89 & 91.60\%
& 0.81 & 1.00 & 1.83 & 1.21 & 81.28\%
& 1.05 & 2.66 & 5.55 & 3.08 & 91.02\% \\
+ VisionSelector
& 45.76 & 90.04 & 147.65 & 94.49 & 56.12\%
& 2.67 & 2.94 & 4.88 & 3.50 & 28.16\%
& 3.29 & 6.23 & 11.96 & 7.16 & 39.21\% \\
+ \textbf{DriveZip (ours)}
& \textbf{24.48} & \textbf{47.16} & \textbf{79.58} & \textbf{50.40} & \textbf{105.21}\%
& \textbf{0.25} & \textbf{0.38} & \textbf{1.28} & \textbf{0.64} & \textbf{154.78}\%
& \textbf{0.53} & \textbf{1.68} & \textbf{4.55} & \textbf{2.25} & \textbf{124.57}\% \\
\rowcolor{black!4}
\multicolumn{16}{c}{\itshape 10\% requested retention; DriveZip: 240/2,400 = 10.00\%} \\
+ VisionZip
& 376.84 & 623.93 & 869.33 & 623.37 & 8.51\%
& 64.88 & 67.12 & 69.78 & 67.26 & 1.47\%
& 65.19 & 66.39 & 67.39 & 66.32 & 4.23\% \\
+ Information Horizon
& 385.61 & 642.63 & 900.01 & 642.75 & 8.25\%
& 89.73 & 90.13 & 90.88 & 90.25 & 1.09\%
& 90.01 & 90.28 & 90.53 & 90.28 & 3.11\% \\
+ GridS
& 26.78 & 51.84 & 86.66 & 55.09 & 96.25\%
& 0.60 & 0.73 & 1.68 & 1.00 & 98.34\%
& 0.78 & 2.39 & 5.42 & 2.86 & 98.07\% \\
+ VisionSelector
& 46.20 & 90.91 & 149.08 & 95.40 & 55.58\%
& 2.84 & 3.13 & 5.19 & 3.72 & 26.50\%
& 3.86 & 7.30 & 14.02 & 8.39 & 33.47\% \\
+ \textbf{DriveZip (ours)}
& \textbf{24.01} & \textbf{46.56} & \textbf{78.97} & \textbf{49.85} & \textbf{106.38}\%
& \textbf{0.02} & \textbf{0.17} & \textbf{1.58} & \textbf{0.59} & \textbf{167.92}\%
& \textbf{0.25} & \textbf{1.73} & \textbf{5.30} & \textbf{2.43} & \textbf{115.75}\% \\
\bottomrule
\end{tabular}
}
\par\vspace{3pt}
\parbox{\textwidth}{\footnotesize
All planning metrics follow BEV-Planner~\cite{li2024bevplanner}.
Avg. denotes the mean over the 1, 2, and 3\,s horizons.
Rel. is computed as $100\times\mathrm{Avg}_{\mathrm{Dense}}/\mathrm{Avg}_{\mathrm{method}}$
using unrounded values where available. Dense denotes the uncompressed planner
with its original connector. Bold marks the best result among compressed
methods for each host and retention ratio. At each horizon, an invalid
prediction counts as both a collision and a road-boundary intersection.
Its L2 error is computed using a zero trajectory.}
\end{table*}

\subsubsection{Patch Assignment}
We combine image-plane proximity and relative depth for geometry-aware grouping:
\begin{equation}
d_{ic}^{\mathrm{grp}}
=\frac{1}{1+\eta}
\left[
\frac{\|u_i-u_c\|_2^2}{\mu_{xy}}
+\eta\frac{(g_i-g_c)^2}{\mu_g}
\right],
\end{equation}
where $u_i$ is the normalized image position, and $\mu_{xy}$ and $\mu_g$ are the mean squared pairwise distances in position and depth. The adaptive weight $\eta$ is the fraction of depth variance unexplained by image-row means, reducing depth guidance when it follows vertical position. For constant depth, we use position alone.

Non-representatives are assigned to $\argmin_{c\in\mathcal S_K}d_{ic}^{\mathrm{grp}}$, while representatives retain their own groups, yielding $K$ nonempty groups $\{\mathcal C_c\}$ that partition all source units.

\subsubsection{Bounded Feature Aggregation}
A shared scorer estimates member contributions using content embeddings $z_i,z_c$, semantic evidence $\mathbf e_i=(a_i,r_i)$ and $\mathbf e_c$, and relative position. The scorer and content encoder are jointly optimized under the trajectory planning objective. We compute bounded scores and normalize them within each group:
\begin{equation}
\begin{aligned}
\tilde{s}_{ic}&=\psi_b([z_i;z_c;\mathbf e_i;\mathbf e_c;u_i-u_c]),\\
\alpha_{ic}&=
[\operatorname{softmax}_{j\in\mathcal C_c}
(\tilde{s}_{jc})]_i,\\
Y_{c,p}&=\sum_{i\in\mathcal C_c}\alpha_{ic}X_{i,p},
\quad p=1,\ldots,P.
\end{aligned}
\end{equation}
Here $\psi_b$ denotes the scorer with bounded output. Compact units retain their representatives' positions for subsequent ViT blocks and the host connector.

\section{Experiments}
\label{sec:experiments}

\begin{table*}[t]
\centering
\caption{Reactive and non-reactive driving simulation at 10\% visual retention.}
\label{tab:simulation-planning}
\fontsize{9}{10.5}\selectfont
\renewcommand{\arraystretch}{1.15}
\setlength{\tabcolsep}{3pt}
\begin{minipage}{\textwidth}
\centering
\textit{(a) NeuroNCAP reactive closed-loop driving, three-view ImpromptuVLA}\par\smallskip

\begin{tabular*}{\textwidth}{@{\extracolsep{\fill}}lrrrrrrrrr@{}}
\toprule
Method & \multicolumn{5}{c}{NCAP $\uparrow$} & \multicolumn{4}{c}{Collision rate (\%) $\downarrow$} \\
\cmidrule(lr){2-6}\cmidrule(lr){7-10}
 & Mean & Macro & Stationary & Frontal & Side & C@0s & C@1s & C@2s & C@3s \\
\midrule
Dense & 2.14 & 2.02 & 2.50 & 0.85 & 2.72 & 66.00 & 64.00 & 65.00 & 65.00 \\
\midrule
+ VisionZip & 2.16 & 1.97 & \textbf{2.71} & \textbf{1.01} & 2.20 & 65.00 & 62.00 & 62.00 & 61.00 \\
+ Information Horizon & 0.72 & 0.50 & 1.36 & 0.00 & 0.15 & 88.00 & 86.00 & 86.00 & 87.00 \\
+ GridS & 2.11 & 1.99 & 2.47 & 0.99 & 2.49 & 66.00 & 63.00 & 62.00 & 64.00 \\
+ VisionSelector & 1.96 & 1.80 & 2.42 & 0.86 & 2.12 & 71.00 & 68.00 & 68.00 & 68.00 \\
+ \textbf{DriveZip (ours)} & \textbf{2.22} & \textbf{2.07} & 2.68 & 0.96 & \textbf{2.57} & \textbf{64.00} & \textbf{61.00} & \textbf{60.00} & \textbf{61.00} \\
\bottomrule
\end{tabular*}
\end{minipage}

\par\medskip
\begin{minipage}{\textwidth}
\centering
\textit{(b) NAVSIM v1.1 non-reactive simulation, Qwen-Drive-1.0-4B-SFT}\par\smallskip

\begin{tabular*}{\textwidth}{@{\extracolsep{\fill}}lrrrrrrr@{}}
\toprule
Method & PDMS $\uparrow$ & NC $\uparrow$ & DAC $\uparrow$ & EP $\uparrow$ & TTC $\uparrow$ & Comfort $\uparrow$ & DDC $\uparrow$ \\
\midrule
Dense & 92.01 & 98.14 & 96.38 & 92.25 & 94.26 & 99.99 & 98.63 \\
+ fine-tuned Merger & 90.91 & 98.48 & 95.09 & 91.05 & 94.35 & 99.97 & 98.30 \\
\midrule
+ VisionZip & 80.80 & 94.13 & 90.45 & 83.06 & 85.28 & 99.98 & 97.00 \\
+ Information Horizon & 84.27 & 95.58 & 91.94 & 85.40 & 89.18 & 99.98 & 97.15 \\
+ GridS & 77.81 & 95.07 & 85.94 & 79.37 & 86.70 & 99.97 & 95.42 \\
+ VisionSelector & 80.01 & 94.66 & 87.88 & 81.45 & 88.54 & 99.97 & 95.73 \\
+ \textbf{DriveZip (ours)} & \textbf{87.55} & \textbf{97.15} & \textbf{93.19} & \textbf{88.60} & \textbf{91.39} & \textbf{99.99} & \textbf{97.98} \\
\bottomrule
\end{tabular*}
\end{minipage}

\end{table*}

\subsection{Experimental Details}

\subsubsection{Foundation Models}
On nuScenes, ImpromptuVLA-7B uses one $1596\times1596$ front image (3,249 LLM visual states), and OmniDrive-L uses six synchronized $640\times640$ views (2,400 states). Both preserve the four positions of each $2\times2$ cell through the visual suffix. ImpromptuVLA's frozen Merger or OmniDrive-L's four-position pooling maps each cell to one state. On NAVSIM, Qwen-Drive-1.0-4B-SFT uses the current frame and three historical frames from each of three forward cameras. After block 16, each image retains 10\% of its tokens: 88 of 880 per current frame and 18 of 180 per historical frame, or 426 of 4,260 in total. Its Direct Planning expert generates one trajectory per window.

\subsubsection{Benchmark Protocols}
On nuScenes~\cite{caesar2020nuscenes}, the single-view ImpromptuVLA compressor uses 21,392 training records from 626 scenes and 2,400 development records from 70 scenes. OmniDrive-L uses their union for training (23,792 records from 696 scenes). Both hosts are evaluated on the same 6,019 records from 150 validation scenes using L2 displacement error, collision rate, and road-boundary intersection rate at 1, 2, and 3\,s, following BEV-Planner~\cite{li2024bevplanner}.
For reactive closed-loop evaluation on NeuroNCAP~\cite{ljungbergh2024neuroncap}, we train a separate three-view ImpromptuVLA compressor on the same 21,392 records and conduct 100 matched rollouts per method across 20 scenarios, reporting mean and macro NCAP scores and collision rates at 0, 1, 2, and 3\,s.
For Qwen-Drive, we follow the NAVSIM v1.1 navtrain and navtest splits~\cite{dauner2024navsim}, retaining 56,806 training and 12,131 test windows after image availability and temporal spacing checks. We report the Predictive Driver Model Score (PDMS), which assesses safety, drivable-area compliance, progress, and comfort in non-reactive simulation. Detailed data filtering and evaluation protocols are provided in the supplement.

\subsubsection{Comparative Baselines}
VisionZip~\cite{yang2025visionzip} and Information Horizon~\cite{wang2026informationhorizon} perform training-free compression and pruning, respectively. GridS~\cite{feng2026grids} learns a resampler and VisionSelector~\cite{zhu2025visionselector} a pruning policy on each host. FastDriveVLA~\cite{cao2026fastdrivevla} provides a published driving-specific pruning reference. Dense is the original planner. Full-retention controls fine-tune the OmniDrive-L projector or the Qwen-Drive Merger.

\begin{table*}[t]
\centering
\caption{Inference latency and speedup at requested 10\% retention.}
\label{tab:efficiency-keep10-partial}
\fontsize{8}{9.5}\selectfont
\renewcommand{\arraystretch}{1.25}
\setlength{\tabcolsep}{2.4pt}
\resizebox{\textwidth}{!}{%
\begin{tabular}{@{}l|rr|rr|rr|rr@{}}
\toprule
Method & \multicolumn{2}{c|}{ImpromptuVLA / HF+FA2} & \multicolumn{2}{c|}{OmniDrive-L / HF+FA2} & \multicolumn{2}{c|}{ImpromptuVLA / SGLang} & \multicolumn{2}{c}{Qwen-Drive / FA2} \\
& Latency (s) $\downarrow$ & Speedup $\uparrow$ & Latency (s) $\downarrow$ & Speedup $\uparrow$ & Latency (s) $\downarrow$ & Speedup $\uparrow$ & Latency (s) $\downarrow$ & Speedup $\uparrow$ \\
\midrule
Dense & 
1.30 $\pm$ 0.0041 & 1.00$\times$ &
1.03 $\pm$ 0.0012 & 1.00$\times$ &
8.53 $\pm$ 0.0663 & 1.00$\times$ &
0.42 $\pm$ 0.00162 & 1.00$\times$ \\
\midrule
+ VisionZip & 
1.12 $\pm$ 0.0058 & 1.17$\times$ &
0.73 $\pm$ 0.0021 & 1.41$\times$ &
8.27 $\pm$ 0.0421 & 1.03$\times$ &
0.33 $\pm$ 0.00113 & 1.27$\times$ \\
+ Information Horizon & 
1.11 $\pm$ 0.0132 & 1.18$\times$ &
0.75 $\pm$ 0.0031 & 1.37$\times$ &
8.43 $\pm$ 0.0332 & 1.01$\times$ &
0.33 $\pm$ 0.00353 & 1.27$\times$ \\
+ GridS & 
1.15 $\pm$ 0.0040 & 1.14$\times$ &
0.68 $\pm$ 0.0020 & 1.52$\times$ &
7.21 $\pm$ 0.0288 & 1.18$\times$ &
0.32 $\pm$ 0.00109 & 1.30$\times$ \\
+ VisionSelector & 
1.14 $\pm$ 0.0063 & 1.14$\times$ &
0.68 $\pm$ 0.0018 & 1.51$\times$ &
8.34 $\pm$ 0.0226 & 1.02$\times$ &
0.32 $\pm$ 0.0106 & 1.30$\times$ \\
\textbf{+ DriveZip (ours)} &
\textbf{0.98 $\pm$ 0.0035} & \textbf{1.32$\times$} &
\textbf{0.63 $\pm$ 0.0009} & \textbf{1.64$\times$} &
\textbf{6.11 $\pm$ 0.0399} & \textbf{1.40$\times$} &
\textbf{0.31 $\pm$ 0.00102} & \textbf{1.33$\times$} \\
\bottomrule
\end{tabular}%
}
\par\vspace{3pt}
\parbox{\textwidth}{\footnotesize Latency is reported as mean $\pm$ SD per sample or request after warm-up. Timing begins at batch retrieval for nuScenes, before image preprocessing for NeuroNCAP, and at host-to-device transfer for NAVSIM, and ends upon trajectory generation. HF+FA2 denotes Transformers with FlashAttention-2. Speedup is computed from unrounded mean latencies relative to Dense within each configuration. }
\end{table*}

\subsubsection{Experiment Setup}
\label{sec:setup}
All training and inference experiments are conducted on a single NVIDIA RTX PRO 6000 GPU. Both training stages use AdamW with weight decay 0.01 and a base learning rate of $10^{-4}$ across all three hosts. In the first stage, we train the evidence heads for two epochs using VGGT~\cite{wang2025vggt} as the frozen depth teacher. In the second stage, we freeze the heads and train the content encoder and shared scorer for one epoch per retention ratio from a common initialization. Both stages converge within these training budgets, and their final checkpoints are used. The evidence checkpoint is shared across retention ratios for the same host, view configuration, and compression layer. The content embedding dimension is 128, the scorer's output layer is zero-initialized to ensure uniform initial weights, and $\lambda=0.1$. On nuScenes, the planning loss is the negative log-likelihood of the target trajectory. All trained OmniDrive-L methods fine-tune the projector at $3\times10^{-5}$, while Qwen-Drive methods share the same SFT initialization, with trained methods fine-tuning the Merger. For inference, ImpromptuVLA generates up to 512 new tokens in both single-view Transformers with FlashAttention-2 and three-view SGLang configurations, while OmniDrive-L allows up to 96. Under SGLang, Dense and \method{} generate an average of 133.1 and 133.9 tokens per request, respectively. Qwen-Drive operates in planning-only mode, generating a 50-pose trajectory through 10 flow integration steps.

\begin{figure}[t]
\centering
\includegraphics[width=\linewidth]{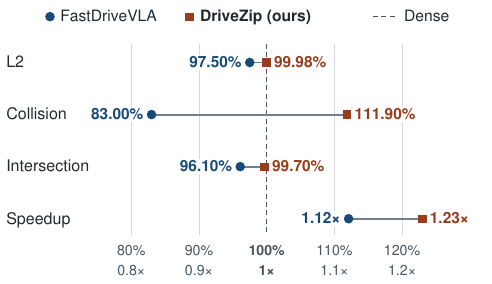}
\caption{Cross-study reference comparison with FastDriveVLA at 25\% retention under different experimental protocols. Results are normalized to each study's respective Dense planner. The dashed line denotes the Dense reference (100\% for planning metrics and $1\times$ for speedup). FastDriveVLA's planning results are taken from Table~1 of~\cite{cao2026fastdrivevla}.}
\label{fig:fastdrive-reference25}
\end{figure}

\subsection{Main Results}

\subsubsection{ImpromptuVLA Open-Loop Planning}
\method{} achieves the lowest or jointly lowest average collision and road-boundary intersection rates among the evaluated compression methods at both retention ratios (Table~\ref{tab:open-all}). Meanwhile, its average L2 error remains within approximately 1\% of Dense under both budgets, indicating limited degradation in trajectory accuracy.

\subsubsection{OmniDrive-L Open-Loop Planning}
Existing compression methods exhibit substantial performance degradation in the six-view OmniDrive-L setting (Table~\ref{tab:open-all}), while even the strongest baseline, GridS, underperforms Dense. In contrast, \method{} consistently outperforms Dense across all evaluated metrics and horizons at both retention ratios, reducing the average collision rate by approximately 40\% with only 10\% of visual tokens retained. Fine-tuning the projector at full retention yields only modest safety gains at the expense of increased displacement error, suggesting that projector adaptation alone cannot account for the improvements achieved by \method{}.

\subsubsection{ImpromptuVLA Reactive Closed-Loop Driving}
\method{} is the only compression method to achieve higher mean and macro NCAP scores than Dense, increasing them from 2.14 to 2.22 and from 2.02 to 2.07, respectively (Table~\ref{tab:simulation-planning}a). Moreover, \method{} achieves the lowest or jointly lowest collision rates across all evaluated horizons. These results suggest that \method{} can preserve planning-relevant information under aggressive compression in reactive closed-loop driving.

\subsubsection{Qwen-Drive Non-Reactive Simulation}
On the multi-view and multi-frame Qwen-Drive model, \method{} achieves the highest PDMS, drivable-area compliance (DAC), and ego progress (EP) among the evaluated compression methods (Table~\ref{tab:simulation-planning}b). At 10\% retention, \method{} achieves a PDMS of 87.55, surpassing the strongest compression baseline by 3.28 points while retaining 95.2\% of the original Dense score. Fine-tuning the Merger at full retention reduces PDMS from 92.01 to 90.91, suggesting that Merger adaptation alone does not explain the advantage of \method{} over competing compression methods.

\subsubsection{Inference Efficiency}
\method{} achieves the lowest inference latency across all four evaluated configurations, delivering end-to-end speedups of 1.32--1.64$\times$ over Dense (Table~\ref{tab:efficiency-keep10-partial}). By compressing intermediate visual features, \method{} reduces computation in both subsequent ViT blocks and the language model, which is particularly evident under SGLang, where \method{} achieves a 1.40$\times$ speedup compared with 1.18$\times$ for the fastest competing compression method, reducing request latency by 28\%. 

\begin{table*}[t]
\centering
\caption{Ablations at 25\% and 10\% visual retention on 6,019 nuScenes records.}
\label{tab:arg-ablation}
\fontsize{8}{9.6}\selectfont
\setlength{\tabcolsep}{0pt}
\begin{tabular*}{\textwidth}{@{\extracolsep{\fill}}lrrrrrrrrrrrr@{}}
\toprule
& \multicolumn{6}{c}{25\% retention} & \multicolumn{6}{c}{10\% retention} \\
\cmidrule(lr){2-7}\cmidrule(lr){8-13}
& \multicolumn{3}{c}{ImpromptuVLA} & \multicolumn{3}{c}{OmniDrive-L}
& \multicolumn{3}{c}{ImpromptuVLA} & \multicolumn{3}{c}{OmniDrive-L} \\
\cmidrule(lr){2-4}\cmidrule(lr){5-7}\cmidrule(lr){8-10}\cmidrule(lr){11-13}
Variant & Avg. L2 & Avg. C & Avg. I & Avg. L2 & Avg. C & Avg. I
        & Avg. L2 & Avg. C & Avg. I & Avg. L2 & Avg. C & Avg. I \\
\midrule
\textbf{DriveZip (ours)} & \textbf{31.87} & \textbf{0.23} & \textbf{1.85} & \textbf{50.40} & \textbf{0.64} & \textbf{2.25} & \textbf{32.19} & \textbf{0.22} & \textbf{2.03} & \textbf{49.85} & \textbf{0.59} & \textbf{2.43} \\
\midrule
\multicolumn{13}{@{}c@{}}{\textit{(a) Evidence components}} \\
w/o Actor Support & 
\underline{31.85} & 0.24 & 1.97 & \underline{50.07} & 0.68 & 2.38 & 32.21 & 0.24 & 2.17 &
\underline{49.15} & 0.64 & 2.53 \\
w/o Road Support & 
31.93 & 0.24 & 2.00 & 
52.54 & 0.82 & 2.45 &  
\underline{32.09} & 0.23 & 2.14 & 
49.85 & 0.61 & 2.51 \\
w/o Footprint Term &
\underline{31.84} & 0.25 & 1.94 &
51.96 & 0.87 & 2.43 &
32.24  & 0.27 & 2.15 & 
49.94  & 0.64 & 2.61 \\
w/o Geometry & 
32.07 & 0.24 & 1.98 & 
51.27 & 0.70 & \underline{2.15} & 
32.20 & 0.25 & 2.12 &
49.93 & \underline{0.58} & 2.48 \\
w/o All Evidence & 
32.12 & 0.26 & 2.09 & 
51.28 & 0.79 & 2.48 &
32.58 & 0.30 & 2.25 &
50.46 & 0.69 & 2.61 \\
\midrule
\multicolumn{13}{@{}c@{}}{\textit{(b) Selection, grouping, and pooling}} \\
Visual-only selection & 
31.92 & 0.27 & 1.92 & 
50.57 & 0.67 & 2.31 &  
32.28 & 0.26 & 2.20 &  
\underline{49.77} & 0.65 & 2.60 \\
Intense A/R selection & 
31.98 & 0.24 & 1.97 & 
52.79 & 0.70 & 2.38 &  
\underline{32.10} & 0.25 & 2.14 &  
\underline{49.50} & 0.63 & 2.43 \\
Similarity-based grouping & 
32.06 & 0.26 & 1.95 & 
51.10 & 0.68 & 2.34 & 
32.24 & 0.25 & 2.25 &  
49.91 & 0.66 & 2.53 \\
Mean pooling & 
31.99 & 0.25 & 1.99 & 
\underline{50.28} & 0.70 & 2.29 &
32.23 & 0.26 & 2.10 &
49.93 & 0.68 & 2.55 \\
\bottomrule
\end{tabular*}
\par\vspace{3pt}
\parbox{\textwidth}{\footnotesize
L2 displacement (cm), collision rate (C, \%), and road-boundary intersection rate (I, \%) are averaged over 1, 2, and 3\,s. Lower is better.
The bold row gives the full model. Underlining marks values below its result for the same metric, host, and retention ratio.
In (a), removing $A$ or $R$ disables it in selection and pooling, and removing $G$ drops depth from grouping. The footprint variant removes only the object-footprint term from the Road Support target.
In (b), visual-only and intense A/R selection set $\lambda$ to 0 and 1, respectively. Similarity-based grouping replaces relative depth with visual similarity while retaining the image-plane distance term.}
\end{table*}

\subsubsection{Comparison with Published FastDriveVLA Results}
As FastDriveVLA cannot be reproduced in our experimental setup, we compare with its published results at 25\% retention~\cite{cao2026fastdrivevla}. Figure~\ref{fig:fastdrive-reference25} presents planning metrics and inference speedups normalized to each method's respective Dense baseline. \method{} exhibits more favorable relative planning performance, particularly in collision rate, and a higher reported speedup. Although differences in experimental protocols preclude a direct comparison, these results provide a reference for the planning--efficiency trade-off of \method{}.

\begin{figure}[t]
\input{figures/omni_example}
\end{figure}

\subsection{Ablation Analysis}

\subsubsection{Evidence Components}
Table~\ref{tab:arg-ablation}(a) examines the contribution of individual evidence signals. Removing all evidence signals degrades overall planning performance across both hosts and retention ratios, supporting the benefit of evidence-guided compression. Removing Actor or Road Support generally increases collision and road-boundary intersection rates, while omitting the footprint term consistently degrades both metrics across the four settings. The contribution of relative depth varies across hosts, retention ratios, and planning metrics, reflecting different trade-offs between displacement accuracy and safety-related performance. As illustrated in Fig.~\ref{fig:omni-qualitative}, relative depth changes patch assignments even when the representatives remain fixed, providing geometric cues complementary to image-plane proximity. Overall, the ablations support the proposed combination of semantic and geometric evidence while revealing setting-dependent contributions of individual components.

\subsubsection{Selection, Grouping, and Pooling}
Table~\ref{tab:arg-ablation}(b) evaluates the three compression steps. Visual-only selection removes explicit semantic guidance, whereas stronger semantic weighting introduces metric-dependent trade-offs. The default $\lambda=0.1$ provides a favorable balance between displacement accuracy and safety-related metrics. Replacing relative depth with visual similarity in the spatial assignment cost or replacing learned aggregation weights with uniform weights generally degrades planning performance. These results support the proposed grouping and aggregation mechanisms, although their contributions vary across metrics and settings.

\begin{figure*}[t]
\centering
\includegraphics[width=\textwidth,trim={0 249.60bp 0 372.60bp},clip]{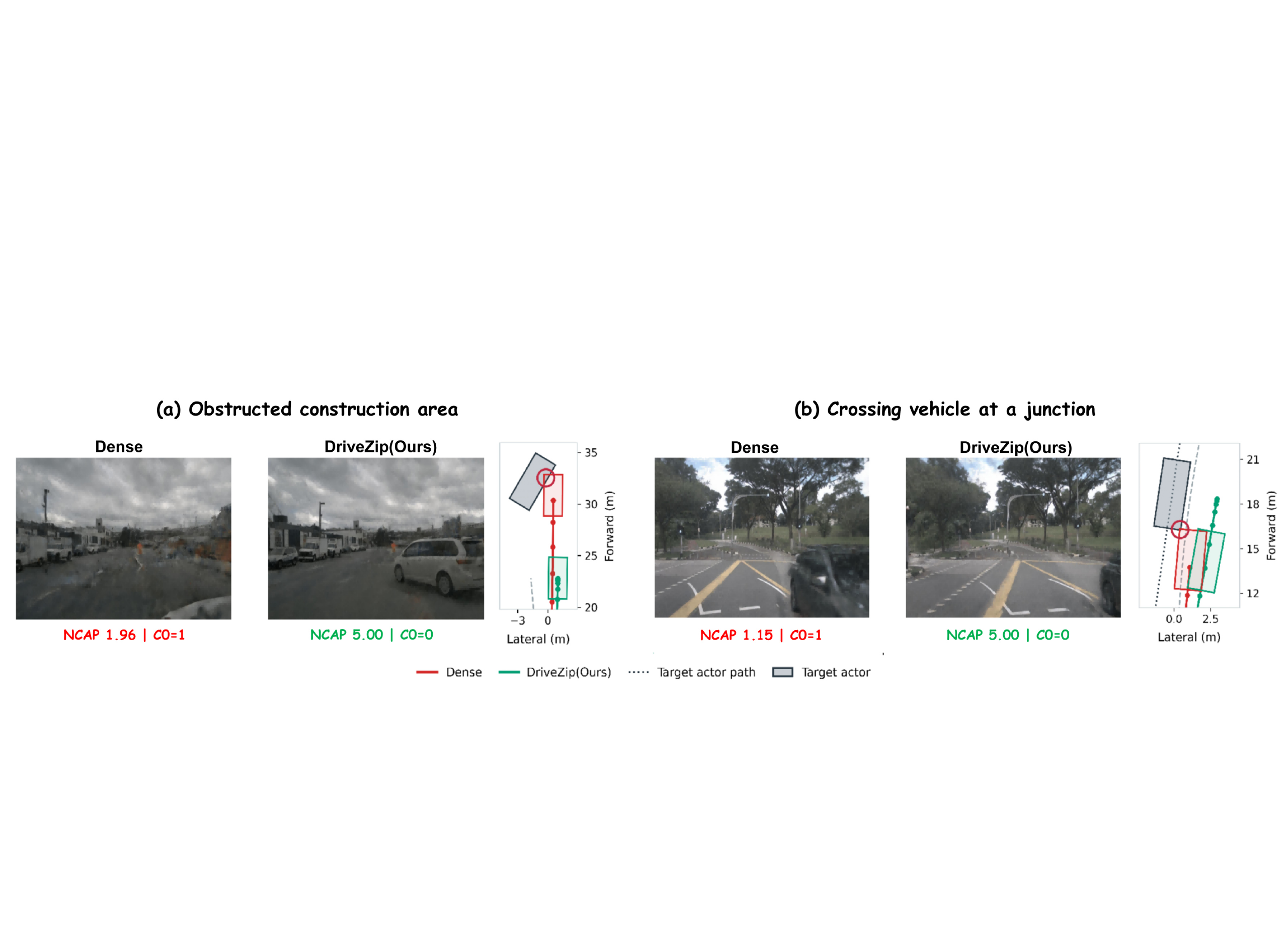}
\caption{Qualitative comparison on two challenging NeuroNCAP
scenarios: (a) an obstructed construction area and
(b) a crossing vehicle at a junction. We visualize camera
observations, NCAP scores, and executed ego trajectories
with vehicle footprints. Red and green denote Dense and
\method{}, respectively. C0 indicates collision occurrence
during the rollout, and red circles mark contact locations.}
\label{fig:closed-multiscene}
\end{figure*}

\subsubsection{Compression Depth}
\setlength{\textfloatsep}{9pt plus 1pt minus 1pt}
\setlength{\dbltextfloatsep}{12pt plus 1pt minus 1pt}
\begin{figure}[!ht]
\centering
\includegraphics[width=\columnwidth]{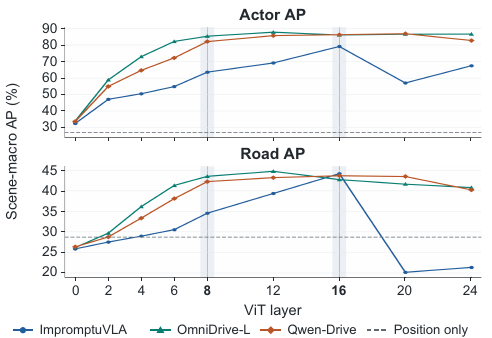}
\caption{Actor and road-boundary AP from frozen ViT features. Boundary scores use differences between adjacent road predictions. Dashed lines denote position-only controls (26.98 and 28.72 AP, respectively), and shaded regions indicate the selected compression depths.}
\label{fig:layer-probes}
\end{figure}

To balance the availability of driving-relevant information with computational savings, we probe intermediate visual features of all three backbones using current front-view images from ImpromptuVLA's internal nuScenes development set, also included in OmniDrive-L compressor training. Probes are fitted on 1,542 images from 45 scenes and evaluated on 858 images from the remaining 25 scenes using scene-macro AP. On a $16\times20$ grid, distance-weighted actor coverage and road coverage are thresholded at 0.25 and 0.50, respectively. Road boundaries separate adjacent cells with different road labels. Position-only controls use positive frequencies per cell or edge in the fitting set. For both ImpromptuVLA settings, we select block~8, the first full-attention block. OmniDrive-L also uses block~8, where both actor and road-boundary AP exceed their position-only baselines. In contrast, Qwen-Drive's actor AP continues to improve from block~8 to block~16 while road-boundary AP remains relatively stable, motivating the choice of block~16 (Fig.~\ref{fig:layer-probes}). These choices balance semantic availability and computational savings rather than targeting peak AP. To validate the selected depths, we retrain the evidence heads and aggregator at alternative layers under matched token budgets (Table~\ref{tab:early-visual-compression}). Compared with block~1, compression after block~8 reduces collision and road-boundary intersection rates on both nuScenes hosts, with mixed effects on displacement accuracy. On NAVSIM, delaying compression from block~8 to block~16 improves PDMS from 82.34 to 87.55 but increases the cumulative ViT token count from 40\% to 70\% of Dense, illustrating the planning--efficiency trade-off.

\begin{table}[t]
\centering
\caption{Compression after different ViT blocks at 10\% retention.}
\label{tab:early-visual-compression}
\fontsize{8.5}{10}\selectfont
\renewcommand{\arraystretch}{1.06}
\setlength{\tabcolsep}{1.4pt}
\begin{tabular*}{\columnwidth}{@{\extracolsep{\fill}}lcrrrr@{}}
\toprule
\multicolumn{6}{@{}l}{\textbf{nuScenes open-loop planning}} \\
Backbone & Cut
& \makecell{ViT tokens\\(\%) $\downarrow$}
& \makecell{Avg. L2\\(cm) $\downarrow$}
& \makecell{Avg. C\\(\%) $\downarrow$}
& \makecell{Avg. I\\(\%) $\downarrow$} \\
\midrule
ImpromptuVLA & L1 & 12.8 & 32.65 & 0.35 & 2.58 \\
             & L8 & 32.5 & \textbf{32.19} & \textbf{0.22} & \textbf{2.03} \\
\addlinespace
OmniDrive-L  & L1 & 13.8 & \textbf{49.35} & 1.02 & 2.86 \\
             & L8 & 40.0 & 49.85 & \textbf{0.59} & \textbf{2.43} \\
\midrule
\multicolumn{6}{@{}l}{\textbf{NAVSIM non-reactive simulation}} \\
Backbone & Cut
& \makecell{ViT tokens\\(\%) $\downarrow$}
& PDMS $\uparrow$ & NC $\uparrow$ & DAC $\uparrow$ \\
\midrule
Qwen-Drive & L1  & 13.8 & 75.16 & 94.41 & 84.12 \\
           & L8  & 40.0 & 82.34 & 95.29 & 90.28 \\
           & L16 & 70.0 & \textbf{87.55} & \textbf{97.15} & \textbf{93.19} \\
\bottomrule
\end{tabular*}
\par\vspace{3pt}
\parbox{\columnwidth}{\fontsize{8}{9.4}\selectfont
Token counts are summed across all $D$ ViT blocks and reported relative to Dense.
For a cut after block $\ell$, this is
$100[\ell N+(D-\ell)K]/(DN)$, where $N$ and $K$ count original and retained tokens. C and I denote collision and road-boundary intersection rates.}
\end{table}

\subsection{Visualization}

Figure~\ref{fig:closed-multiscene} compares two challenging NeuroNCAP scenarios in which the uncompressed Dense planner fails to avoid collisions. In the obstructed construction area, \method{} maintains greater longitudinal clearance from the target vehicle, whereas Dense continues forward and makes contact. At the junction, \method{} adjusts its trajectory laterally to avoid the crossing vehicle, while Dense collides with it. Despite retaining only 10\% of the original visual tokens after compression, \method{} achieves the maximum NCAP score of 5.00 in both scenarios, compared with 1.96 and 1.15 for Dense, respectively. These scenarios illustrate distinct planning requirements: longitudinal clearance in a constrained road segment and lateral adjustment in response to crossing traffic. The observed behaviors align with our objective of preserving information about traffic participants and drivable space during compression.

\section{Conclusion}
We presented \method{}, a geometry- and semantics-guided visual token compression framework that combines driving-oriented representative selection, depth-aware patch assignment, and learned feature aggregation. At 10\% post-compression token retention, \method{} achieves the lowest average collision rates on both nuScenes planners and the highest PDMS on NAVSIM among the evaluated compression methods, while improving both aggregate NCAP scores over Dense on NeuroNCAP. It also delivers end-to-end speedups of 1.32--1.64$\times$ across four inference configurations. Further evaluation across additional reactive scenarios and independent training runs would help assess the reproducibility of the observed differences in NCAP scores and collision rates. Future work will explore lightweight driving world models with compact representations of actor dynamics and road geometry.

\bibliographystyle{IEEEtran}

\renewcommand{\IEEEbibitemsep}{0pt plus .5pt minus .8pt}

\bibliography{references}

\newgeometry{margin=1in}
\renewcommand{\thesection}{S\arabic{section}}
\renewcommand{\theHsection}{supp.\arabic{section}}
\setcounter{section}{0}
\raggedbottom
\setlength{\intextsep}{6pt}
\setlength{\dbltextfloatsep}{9pt plus 2pt minus 2pt}
\twocolumn[{%
\centering
{\Large\bfseries Supplementary Material\par}
\vspace{0.8em}
\begin{minipage}{\textwidth}
\centering
\captionof{table}{Host configurations. Dense tokens count all views and frames at the LLM input per request. The cut is the last full-sequence ViT block. Connector settings apply during planning-supervised training.}
\label{tab:s-hosts}
\small
\begin{tabular*}{\linewidth}{@{\extracolsep{\fill}}llrcll@{}}
\toprule
Model and evaluation & Camera input & \shortstack[r]{Dense LLM\\visual tokens} & Cut & Compressor training & Connector \\
\midrule
ImpromptuVLA / nuScenes & 1 view, 1 frame & 3,249 & L8 & 21,392 records & Frozen Merger \\
ImpromptuVLA / NeuroNCAP & 3 views, 1 frame & 5,472 & L8 & 21,392 records & Frozen Merger \\
OmniDrive-L / nuScenes & 6 views, 1 frame & 2,400 & L8 & 23,792 records & Tuned projector \\
Qwen-Drive / NAVSIM & 3 views, 4 frames & 4,260 & L16 & 56,806 windows & Tuned Merger \\
\bottomrule
\end{tabular*}
\end{minipage}

\par\vspace{0.7em}
}]

\section{Host Configurations}
Table~\ref{tab:s-hosts} summarizes the four evaluated configurations.

\subsection{ImpromptuVLA-7B}
On nuScenes, the frozen Merger maps each compact $2\times2$ unit to one LLM token, yielding 812 or 324 tokens at requested 25\% or 10\% retention. NeuroNCAP uses separate budgets for its three views and separately trained evidence heads and aggregator on the same nuScenes records.

\subsection{OmniDrive-L}
The native connector pools each $40\times40$ EVA grid to $20\times20$ before projection. Compression retains 100 or 40 units per view at 25\% or 10\% retention, preserving four feature positions per unit until pooling. The full-retention projector control uses all 2,400 states.

\subsection{Qwen-Drive-1.0-4B-SFT}
The \texttt{planner-sft} checkpoint operates in Direct Planning mode. Frames are spaced 0.5\,s apart, and compression operates independently per image without cross-view or cross-frame grouping. All trained methods fine-tune the native Merger from the same SFT initialization.

\begin{table*}[t]
\centering
\caption{Paired NeuroNCAP differences (\method{} at 10\% retention minus each comparator). VisionZip and GridS also retain 10\%. Brackets denote 95\% bootstrap intervals; collision-rate differences are in percentage points (pp).}
\label{tab:s-ncap-bootstrap}
\small
\begin{tabular*}{\textwidth}{@{\extracolsep{\fill}}lcccc@{}}
\toprule
Comparator & $\Delta$ Mean NCAP $\uparrow$ & $\Delta$ Macro NCAP $\uparrow$ & $\Delta$ C@0s (pp) $\downarrow$ & $\Delta$ C@3s (pp) $\downarrow$ \\
\midrule
Dense & $+0.079\;[-0.123,+0.297]$ & $+0.046\;[-0.196,+0.304]$ & $-2\;[-7,+2]$ & $-4\;[-11,+2]$ \\
VisionZip & $+0.065\;[-0.032,+0.173]$ & $+0.097\;[-0.030,+0.238]$ & $-1\;[-3,0]$ & $0\;[-4,+5]$ \\
GridS & $+0.116\;[-0.188,+0.385]$ & $+0.085\;[-0.297,+0.397]$ & $-2\;[-9,+5]$ & $-3\;[-11,+4]$ \\
\bottomrule
\end{tabular*}
\end{table*}

\begin{figure*}[!t]
\centering
\includegraphics[width=\linewidth]{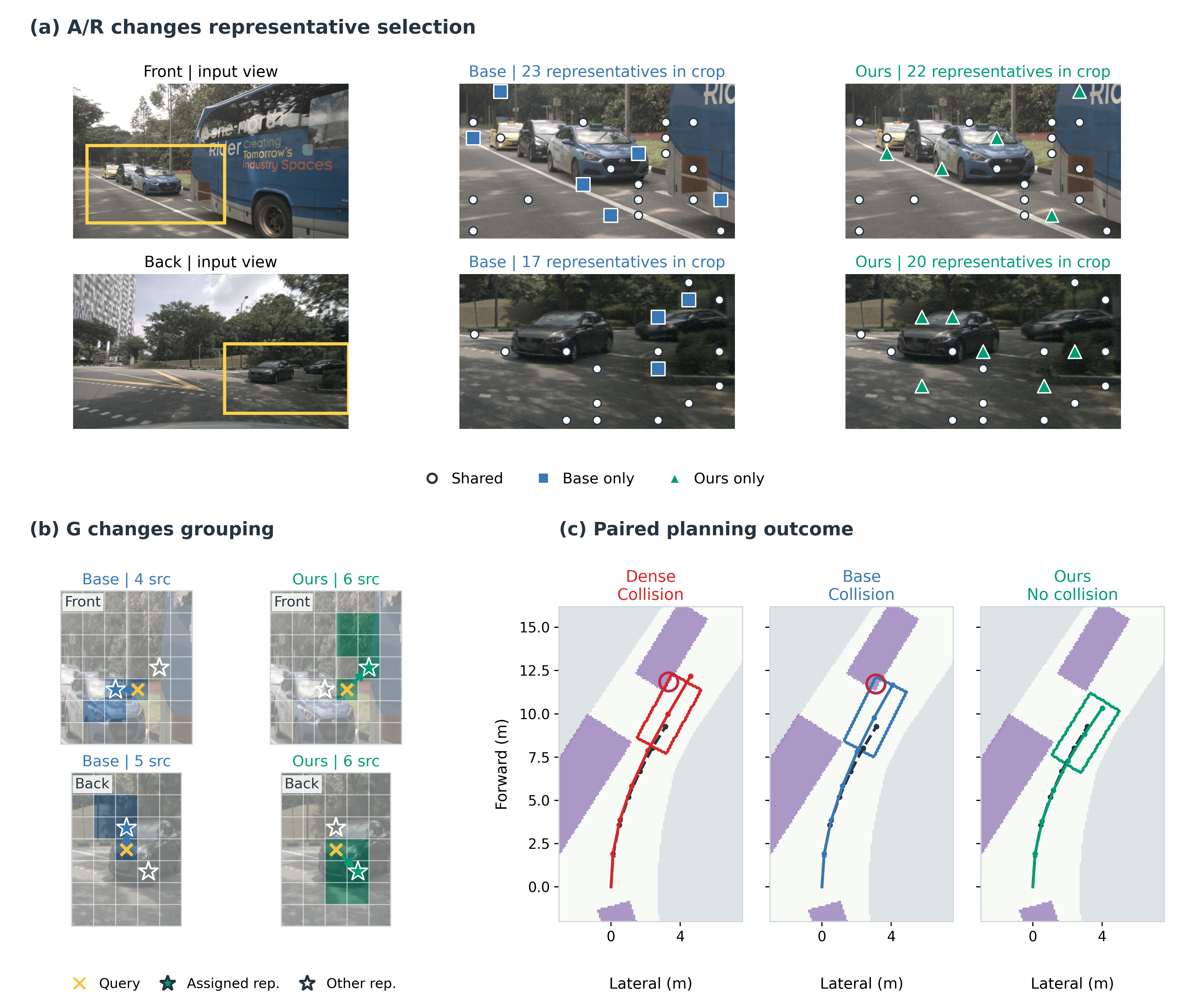}
\caption{OmniDrive-L on a nuScenes sample at 25\% retention. Base uses similarity-based representative selection, image-plane distance for grouping, and a standard feature aggregator. (a) White circles mark shared representatives, blue squares those selected only by Base, and green triangles those selected only by \method{}. Counts refer to the yellow crops. (b) With representatives fixed, the cross marks a source cell, filled and hollow stars its assigned and alternative representatives, and shading the group membership. Counts labeled \emph{src} denote group sizes. (c) Predicted ego footprints and trajectories are shown against annotated occupancy (purple); red rings mark collisions.}
\label{fig:s-omni}
\end{figure*}

\subsection{Actor and Road Targets}
Both ImpromptuVLA configurations and OmniDrive-L use Eq.~\eqref{eq:road-target} on nuScenes. At each subcell center of a regular $2\times2$ grid, a forward ground-plane intersection on the drivable map scores one ($0$ otherwise). The prior $m_i$ averages all four samples, including those inside projected boxes. Only $(1-b_i)$ attenuates this prior, giving an approximation of visible road support. The largest single-box coverage $b_i$ can differ from union coverage. The footprint term independently maximizes $s_{io}\omega_o$, where $\omega_o$ is the drivable fraction of actor $o$'s ground footprint. Qwen-Drive uses the projected NAVSIM drivable map directly, without box attenuation or footprint completion.

\section{Evaluation Protocols and Uncertainty Analysis}

\subsection{nuScenes Open-Loop Planning}
Of 28,130 candidate training records from nuScenes v1.0-trainval, 27,968 match 696 scenes. A scene-level split (seed 2027) assigns 626 scenes to ImpromptuVLA training and 70 to development. Requiring six valid future waypoints over 3\,s leaves 21,392 training and 2,400 development records. OmniDrive-L trains on their union. The shared evaluation manifest contains 6,019 records from 150 disjoint validation scenes, covering 5,119 distinct timestamps; repeated entries retain their original weight.

Collision and intersection use the predicted ego footprint. Invalid predictions count as both events and use a zero trajectory for L2 (Table~I of the main paper).

\subsection{NeuroNCAP Reactive Closed-Loop Driving}
NeuroNCAP renders subsequent observations from the ego poses obtained by executing planner commands. Each method is evaluated on the same 20 scenarios with seeds 0--4. Collision-free rollouts receive a score of 5; otherwise, the score is $4\max(0,1-v_i/v_r)$, where $v_i$ is the relative impact speed and $v_r$ is the reference impact speed without evasive action. Mean NCAP averages rollout scores, whereas Macro NCAP averages the mean scores of the stationary, frontal, and side encounter types with equal weight. C@0s is the percentage of rollouts involving an actual collision. C@3s is the percentage in which a collision is predicted at the 3\,s horizon at any planning step.

For Table~\ref{tab:s-ncap-bootstrap}, each of 20,000 bootstrap replicates resamples scenarios with replacement within each encounter type, preserving stratum sizes and all five matched seed pairs for each selected scenario. Against Dense, the observed mean NCAP difference was $+0.079$, with a 95\% interval from $-0.123$ to $+0.297$. The observed actual collision rate was 2 percentage points lower, but its interval ranged from 7 points lower to 2 points higher. 

\begin{figure*}[!t]
\centering
\includegraphics[width=\linewidth]{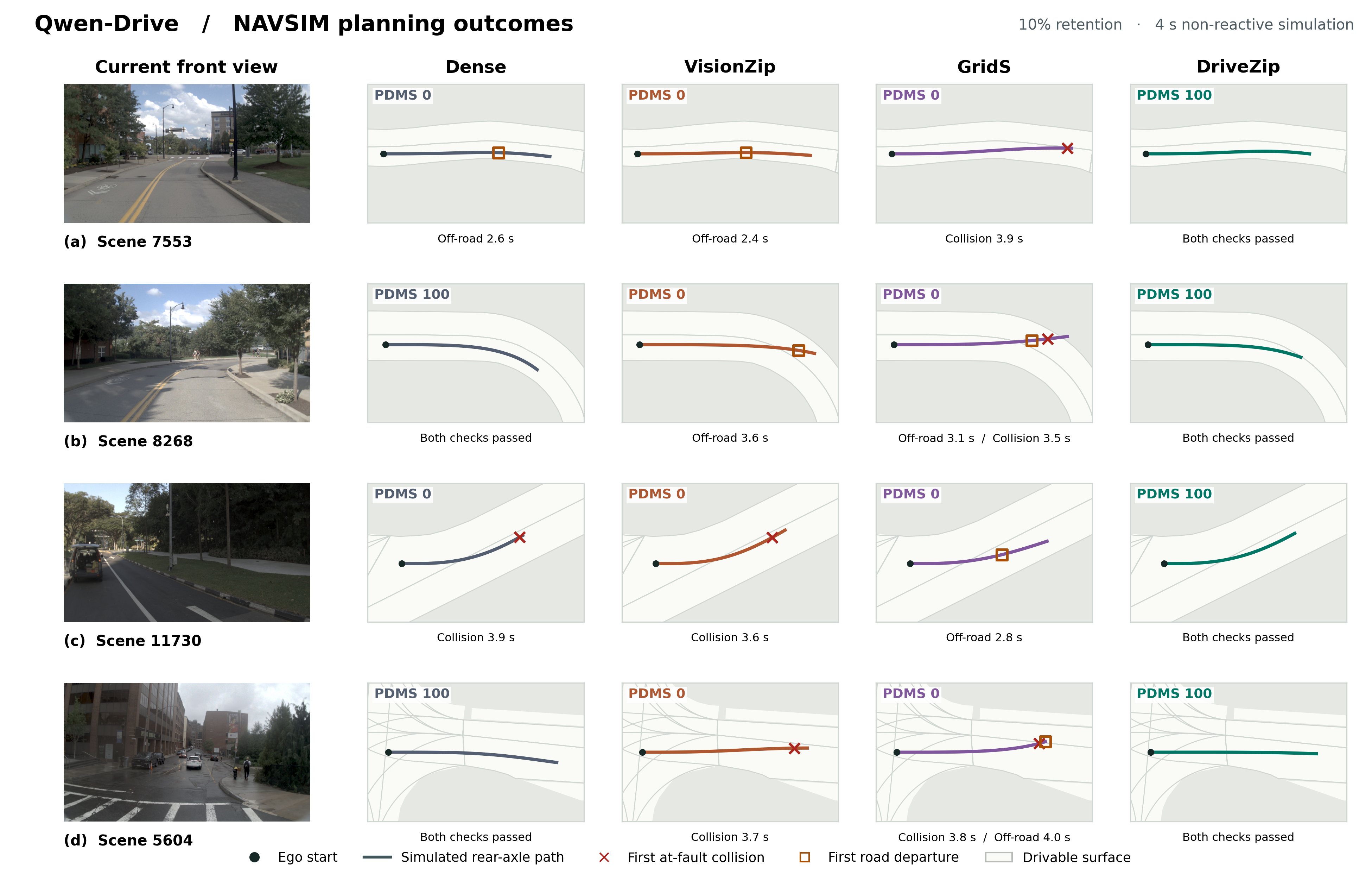}
\caption{Qwen-Drive on NAVSIM v1.1 in four-second non-reactive simulation. Each row pairs the current front view with simulated rear-axle paths for Dense and three compression methods at 10\% retention. Crosses mark the first at-fault collision and squares the first road departure. Each panel reports window-level PDMS on the 0--100 scale.}
\label{fig:s-qwen}
\end{figure*}

\subsection{NAVSIM Non-Reactive Simulation}
Of 103,288 candidate \texttt{navtrain} windows, 45,393 lack at least one of the twelve required images in our local copy, and another 1,089 fail the timestamp check across four input and ten future frames (0.5\,s spacing with approximately 10\,ms tolerance). This leaves 56,806 training windows. On \texttt{navtest}, 15 of 12,146 cached windows fail the input-history timestamp check, leaving 12,131 windows for all methods. Training and test logs are disjoint.

The \href{https://github.com/autonomousvision/navsim/blob/v1.1/navsim/planning/simulation/planner/pdm_planner/scoring/pdm_scorer.py}{NAVSIM v1.1 scorer} evaluates the ego trajectory against recorded traffic over four seconds. On the native $[0,1]$ scale, the Predictive Driver Model Score is
\begin{equation*}
\mathrm{PDMS}=\mathrm{NC}\,\mathrm{DAC}\,
\frac{5\,\mathrm{EP}+5\,\mathrm{TTC}+2\,\mathrm{Comfort}}{12},
\end{equation*}
where NC and DAC denote no-at-fault-collision and drivable-area compliance, and EP and TTC denote ego progress and time-to-collision within bound. Driving direction compliance (DDC) has zero weight in v1.1. Scores are computed per window, averaged, and scaled to $[0,100]$.

\section{Additional Qualitative Results}

\subsection{Representative Selection and Grouping on nuScenes}
Figure~\ref{fig:s-omni} extends Fig.~\ref{fig:omni-qualitative}. At a fixed budget of 100 out of 400 units per view, actor and road guidance selects several additional representatives on or beside the parked cars, even though the front-crop count decreases from 23 to 22. The rear-crop count increases from 17 to 20, including two additional representatives on the nearer car.

With representatives fixed, adding relative depth changes the marked front and rear cells' assignments, increasing their assigned group sizes from four to six and from five to six, respectively. The shared scorer pools each group into one state, yielding 600 states across the six views. In this example, the Dense and Base ego footprints overlap annotated occupancy, whereas the \method{} footprint clears it.

\subsection{Planning Outcomes on NAVSIM}
In Fig.~\ref{fig:s-qwen}, Dense and \method{} pass both checks in scenes 8268 and 5604, whereas VisionZip and GridS each fail at least one. Dense leaves the drivable area in scene 7553 and incurs an at-fault collision in scene 11730. \method{} passes both checks in all four examples. Scene 8268 illustrates how similar initial paths can diverge over the four-second horizon. VisionZip leaves the drivable surface at 3.6\,s. GridS leaves it at 3.1\,s and incurs an at-fault collision at 3.5\,s. In scene 11730, Dense and VisionZip instead receive zero PDMS following collisions, while GridS receives the same score following a road departure. The event markers distinguish these outcomes even when the aggregate score is identical.

\section{Implementation Details}
\begin{table*}[!t]
\centering
\caption{Compression sites in our host implementations. Block indices count completed blocks starting at one. Both ImpromptuVLA configurations use the same sites.}
\label{tab:s-sites}
\small
\renewcommand{\arraystretch}{1.16}
\begin{tabular*}{\linewidth}{@{\extracolsep{\fill}}llll@{}}
\toprule
Method & ImpromptuVLA & OmniDrive-L & Qwen-Drive \\
\midrule
Dense & Full sequence & Full sequence & Full sequence \\
\shortstack[l]{VisionZip, GridS,\\VisionSelector} & After Merger &
\shortstack[l]{After projector\\(following $20\times20$ pooling)} & After Merger \\
Information Horizon &
\shortstack[l]{After Merger, then\\after decoder block 25} &
\shortstack[l]{After projector, then\\after decoder block 28} &
\shortstack[l]{After Merger, then\\after decoder block 29} \\
\method{} & After ViT block 8 & After EVA block 8 & After ViT block 16 \\
\bottomrule
\end{tabular*}
\end{table*}

\subsection{Baseline Compression Sites}
Table~\ref{tab:s-sites} lists compression sites. VisionZip uses final-layer attention statistics. Information Horizon applies DivPrune at the language-model input, followed by additional pruning during prefill.

\enlargethispage{-2\baselineskip}
\subsection{Evidence Heads and Supervision}
Each source unit contains four feature vectors from a $2\times2$ patch cell, with channel width $d=1{,}280$ for ImpromptuVLA and $d=1{,}024$ for OmniDrive-L and Qwen-Drive. Each independently parameterized head applies layer normalization to each vector, flattens the unit, and uses an MLP of widths $4d\to32\to32\to1$, with SiLU after the first two layers. Actor and road outputs use a sigmoid; the depth output is real-valued. The actor, road, pointwise depth, and adjacent-depth loss terms have unit weights.

\paragraph{Depth targets}
For each image, teacher log-depth is standardized using a confidence-weighted mean and standard deviation, with the latter lower-bounded by $10^{-3}$. Only finite, positive depths with finite, positive confidence contribute. The nuScenes export transforms confidence $c$ to $c/(1+c)$ before resampling; Qwen-Drive uses positive teacher confidence directly. For unit $i$, $q_i$ denotes area-averaged confidence, and $g_i^*$ is the confidence-weighted mean standardized log-depth. Qwen-Drive caches both on a $16\times30$ grid and bilinearly interpolates $q$ and $qg^*$ separately before recovering depth by division.

\paragraph{Depth loss normalization}
Both depth terms use Smooth L1 with $\beta=1$. The pointwise term weights each unit by $q_i$ and normalizes by $\sum_i q_i$. The adjacent-depth term uses $q_{ij}=\min(q_i,q_j)$ for horizontal and vertical neighbors $(i,j)\in\mathcal E$. Its denominator is $\sum_{(i,j)\in\mathcal E}q_{ij}$ on nuScenes and $2\sum_i q_i$ for Qwen-Drive. All confidence denominators are lower-bounded by $10^{-8}$.

\subsection{Representative Selection and Assignment}
We extract projected attention keys before rotary position encoding at the cut, restoring image order after window packing where applicable. Attention heads are concatenated per patch; the four patch keys per unit are averaged in FP32 and $\ell_2$-normalized. Cosine distances are clipped to $[0,2]$, with a zero diagonal. ImpromptuVLA and OmniDrive-L additionally divide distances by their per-image off-diagonal mean when positive and use zero distances otherwise. Qwen-Drive uses the clipped distances directly. A common positive scaling of all distances within an image leaves both selection rules unchanged in exact arithmetic.

For grouping, let $g_{rc}$ denote predicted depth at grid row $r$ and column $c$, $\bar g_r$ the row mean, and $\bar g$ the image mean. The adaptive depth weight is
\[
\eta=\frac{\sum_{r,c}(g_{rc}-\bar g_r)^2}
               {\sum_{r,c}(g_{rc}-\bar g)^2}.
\]
For constant depth, $\eta=0$ and assignment uses position alone. Row centering is used only to compute $\eta$; the assignment distance uses the original predicted depths. For $N$ units, $\mu_g=2N\,\mathrm{Var}(g)/(N-1)$, where variance uses divisor $N$. Summing the analogous terms for the two image coordinates yields $\mu_{xy}$.

\subsection{Content Encoder and Bounded Aggregation}
The shared content encoder normalizes each of the four feature vectors, flattens the unit, and applies two affine layers of widths $4d\to128\to128$, each followed by SiLU. The scorer concatenates the member and representative embeddings, their actor and road scores, and their relative image position. Five fixed zero entries complete the 267-dimensional input. A 128-dimensional hidden layer with SiLU and a bias-free scalar output produces score $s_{ic}$.

The bounded scorer $\psi_b$ in Eq.~(8) applies group-wise centering and $\tanh$ to raw scores. With $\bar s_c=|\mathcal C_c|^{-1}\sum_{j\in\mathcal C_c}s_{jc}$, the logits and aggregation weights are
\[
\tilde s_{ic}=\tanh(s_{ic}-\bar s_c),\qquad
\alpha_{ic}=\frac{\exp(\tilde s_{ic})}
                    {\sum_{j\in\mathcal C_c}\exp(\tilde s_{jc})}.
\]
Within a group, weight ratios are bounded by $e^2$. Zero-initializing the final scorer weights gives uniform initial weights. Each member shares one weight across its four feature positions.

\end{document}